\documentclass{article}

\usepackage[preprint]{neurips_2026}

\usepackage[utf8]{inputenc} 
\usepackage[T1]{fontenc}    
\usepackage{hyperref}       
\usepackage{url}            
\usepackage{booktabs}       
\usepackage{amsfonts}       
\usepackage{nicefrac}       
\usepackage{microtype}      
\usepackage{xcolor}         
\usepackage{graphicx} 

\title{Tesseract Mindflow: Synthaesthetic Robotic Painting via Shared Autonomy to Restore Creative Agency for Diverse Abilities}

\author{%
  Justin Baird \\
  Tesseract.art \\
  Singapore \\
  \texttt{justin@tesseract.art} \\
  \And
  Jackie Tan \\
  Mind Interface Company \\
  Singapore \\
  \texttt{jackie@mindinterface.co} \\\And
  Richard Savery \\
  University of Canberra \\
  Australia \\
  \texttt{saveryrichard0@gmail.com} \\
}

\begin{document}

\maketitle

\begin{abstract}
Brain-robot interfaces (BRIs) for persons with severe motor impairments have historically been constrained by the mismatch between the high-dimensional control requirements of robotic systems and the low-bandwidth signals obtainable from non-invasive electroencephalography (EEG). 

This paper introduces Synthaesthetic BCI, a framework unifying lightweight neural sensing, shared autonomy robotics, generative AI, and robotic artistic execution into a single expressive human-machine system. Building upon a multi-year embodied AI and robotic art research program, the proposed framework extends earlier multimodal painting systems toward accessible neural and physiological interaction. Rather than claiming completed high-bandwidth neural intent decoding, the current implementation adopts a practical Muse 2-based architecture using four EEG channels, jaw clench, eye blink, and inertial movement signals to modulate robotic painting through shared autonomy. The system is positioned as a human-centred bridge between gesture-driven robotic co-creation and future non-invasive neural co-creation architectures.\end{abstract}

\section{Introduction}

Assistive robotics has traditionally prioritised functional independence through activities of daily living such as feeding, navigation, and object manipulation. While essential, these systems frequently overlook creative expression, identity maintenance, and psychological agency. For individuals with severe motor impairments, including ALS and high-level spinal injuries, the ability to actively shape and influence the environment remains deeply connected to dignity and autonomy.

Recent developments in EEG foundation models, multimodal reasoning systems, and shared autonomy frameworks have expanded the possibilities for non-invasive brain-robot interfaces. Concurrently, the Synthaesthetic Art framework has demonstrated that robotic systems can operate as collaborative creative agents through the integration of generative AI, robotic painting, and real-time human input [4]. This paper proposes a unified architecture that combines these domains into a practical framework for expressive robotic agency.

The proposed framework emerges from a multi-year body of practice-based research investigating human-machine creative collaboration through robotic painting systems. Earlier work demonstrated real-time robotic painting driven by live musical performance using robotic manipulators and audio feature extraction pipelines [1]. Subsequent systems expanded toward multimodal embodied interaction, live performer collaboration, and questions of authorship in robotic painting [2]. ViolinBrush then introduced expressive gesture transfer and SVG-driven robotic rendering through bow pitch and roll mappings [3]. Later Synthaesthetic Art systems integrated diffusion-based portrait generation, computer vision, LoRA-based stylisation, vectorisation, and robotic execution into a unified co-creative framework [4].

These prior works progressively established the technical and conceptual foundations for translating human intention into robotic artistic agency. The present work extends this trajectory by replacing physical gesture and acoustic inputs with lightweight neural, physiological, and movement signals. In doing so, it reframes the robot not merely as a painting mechanism, but as an expressive prosthetic instrument for users who may no longer be able to externalise intent through conventional motor channels.

\section{Neural Decoding and the Control Bottleneck}

Historically, non-invasive EEG systems have suffered from noisy neural signals, cross-subject variability, limited spatial resolution, and low signal bandwidth. Traditional machine learning pipelines often required extensive calibration and failed to generalise reliably across users or recording sessions. As a result, many non-invasive BCI systems were restricted to highly discrete command vocabularies such as binary selections or directional navigation cues.

Recent EEG foundation models suggest a future path beyond this bottleneck. LaBraM introduced vector-quantised neural tokenisation for stabilising EEG representations across heterogeneous datasets [9]. CBraMod improved spatial generalisation through criss-cross attention and adaptive positional encoding, allowing the model to better capture temporal and hemispheric dependencies in EEG data [10]. REVE extended this concept through scalable 4D positional encoding, enabling arbitrary electrode configurations and robust zero-shot adaptation across recording setups [11].

Brain3D reframed EEG decoding as a multimodal semantic reasoning problem by using intermediate semantic representations rather than attempting direct regression from neural signals to spatial coordinates [12]. This is particularly relevant for creative applications, where preservation of perceptual or expressive intent may matter more than exact Cartesian precision. The lightweight 1BT architecture further demonstrated that efficient edge deployment is feasible for real-time EEG-based assessment on portable hardware [13].

However, these models remain an aspirational direction for the current system rather than its immediate implementation. Many depend on higher channel counts, controlled acquisition conditions, and research-grade hardware that may not be practical for ALS users seeking rapid and emotionally accessible creative interaction. The current Synthaesthetic BCI prototype therefore treats these models as a future roadmap while adopting a pragmatic, low-burden sensing architecture in the present.

\section{Shared Autonomy in Assistive Robotics}

Shared autonomy has emerged as a critical paradigm for assistive robotics because neither fully manual nor fully autonomous control sufficiently satisfies both performance and psychological requirements. Fully manual systems impose substantial cognitive burden on users, particularly when noisy BCI signals must continuously govern high-degree-of-freedom robotic manipulators. Conversely, fully autonomous systems often undermine the user's sense of agency by reducing human participation to simple goal selection.

Benchmarks such as M4Bench demonstrate that shared autonomy can provide a useful balance between task performance and psychological ownership, with users specifying high-level semantic intent while robotic systems manage trajectory planning, grasp synthesis, obstacle avoidance, and low-level kinematics [14]. Similarly, socially aware shared control navigation systems such as CoNav show how user preference, predictive control, and safety constraints can be integrated into assistive mobility systems without fully overriding human intent [15].

Recent work in impedance-driven guidance extends this concept further by establishing bidirectional communication between human and robot through modulation of resistance, smoothness, or trajectory guidance [16]. This principle is directly relevant to Synthaesthetic BCI: the user does not need to command every robotic joint. Instead, the system should preserve expressive influence while absorbing low-level execution complexity.

\section{Evolution of the Synthaesthetic Human-Machine Collaboration Framework}

The Synthaesthetic research program evolved through a sequence of increasingly sophisticated multimodal robotic painting systems. The earliest implementation, Robotic Arm Generative Painting Through Real-time Analysis of Music Performance, introduced a robotic painting system driven directly by violin performance and audio analysis [1]. Using Max/MSP feature extraction pipelines and OSC communication, the system translated onset density, note duration, and amplitude into physical brush gestures executed by a UFactory UArm Swift robotic arm [1]. This work established the foundational audio-to-motion architecture underlying later systems.

Subsequent iterations expanded these concepts into larger-scale collaborative performance environments. Redefining Artistic Boundaries: A Real-Time Interactive Painting Robot for Musicians extended the system toward multimodal live performance using larger robotic manipulators, facial tracking, and expressive performer interaction [2]. These experiments revealed important ambiguities surrounding authorship, machine agency, and the interpretation of musical intent through robotic execution [2]. Performers frequently described the robot not as a passive tool but as an active collaborator within the creative process.

ViolinBrush further refined the embodied interaction paradigm by introducing direct gesture-responsive SVG rendering [3]. Bow roll and pitch were mapped dynamically to robotic stroke jitter, stipple density, and spatial variation [3]. Rather than treating the robot as an autonomous painter, ViolinBrush explicitly framed the system as an expressive prosthesis: a responsive extension of the performer capable of preserving traces of human gesture through robotic motion [3].

The most recent phase of this research trajectory formalised the broader conceptual movement of Synthaesthetic Art [4]. The NeurIPS 2025 system integrated computer vision, diffusion models, LoRA-based stylistic adaptation, vectorisation pipelines, and robotic acrylic portraiture into a unified co-creative workflow [4]. This system established six governing principles: machine-augmented creativity, hybrid intelligence, temporal and spatial fluidity, sensory fusion, algorithmic aesthetics, and decentralised authorship [4].
\begin{figure}
    \centering
    \includegraphics[width=1\linewidth]{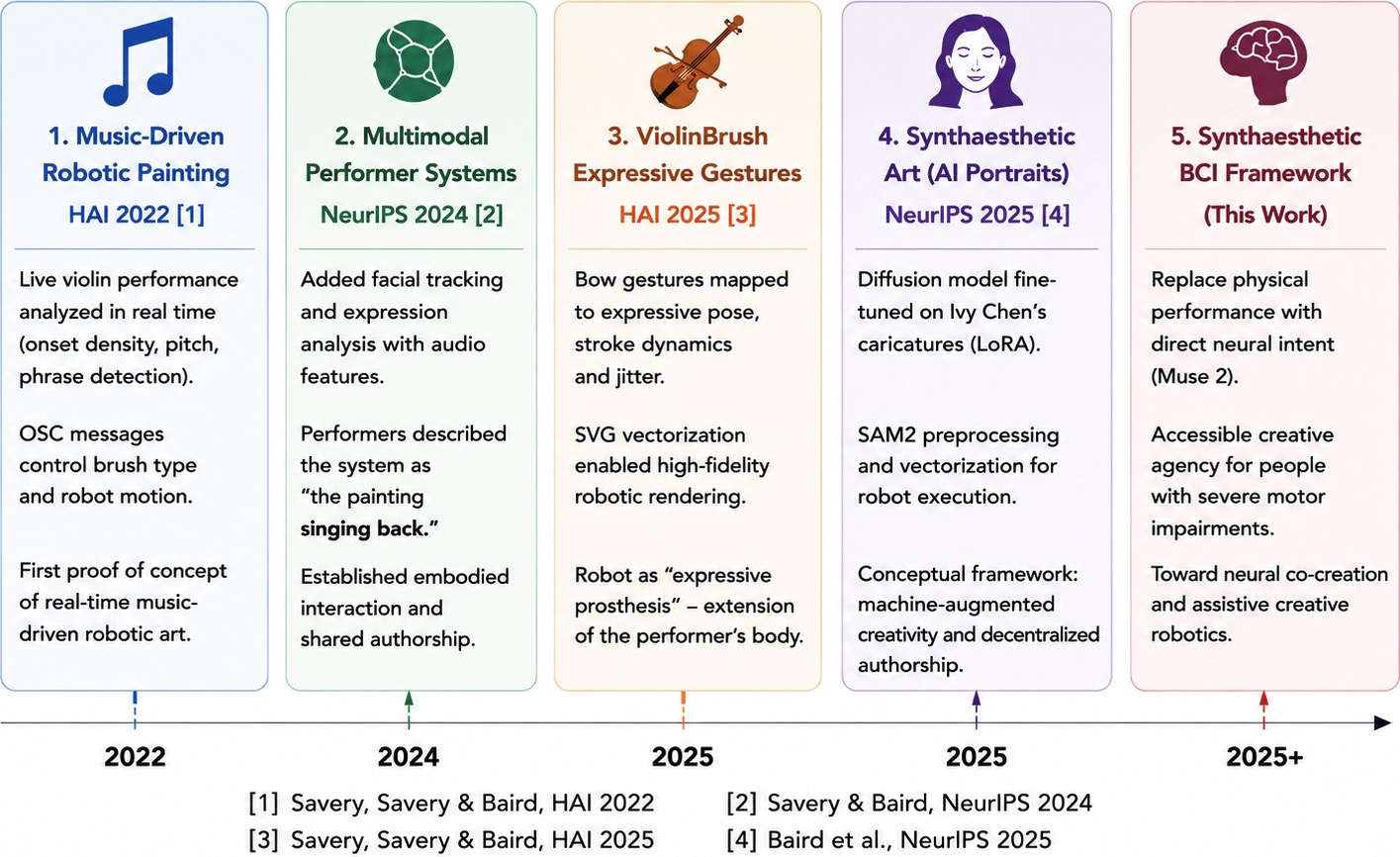}
    \caption{Evolution of Synthaesthetic Research: From acoustic performance to neural intent, expanding human creative agency through successive generations of human-machine collaboration}
    \label{fig:placeholder}
\end{figure}
Across these earlier systems, a recurring limitation emerged: expressive interaction still depended upon preserved physical performance capacity. Whether through violin bowing, vocal performance, facial motion, or gestural modulation, the participant was still required to physically externalise intent through the peripheral nervous system [1-4]. This dependency created a critical accessibility boundary for users with severe motor impairments. The present work addresses this limitation by relocating expressive control from external gesture toward lightweight neural, physiological, and movement-based representation.

\section{The Synthaesthetic BCI Framework}

The proposed Synthaesthetic BCI framework unifies lightweight neural sensing, shared autonomy robotics, and the Synthaesthetic Art pipeline into a practical creative assistive system designed specifically for real-world use by persons with severe motor impairments. Unlike many laboratory-focused BCI systems that rely on high-density EEG caps with conductive gels, extensive calibration procedures, and complex setup requirements, our initial implementation prioritises accessibility, comfort, and rapid creative engagement.

\begin{figure}
    \centering
    \includegraphics[width=1\linewidth]{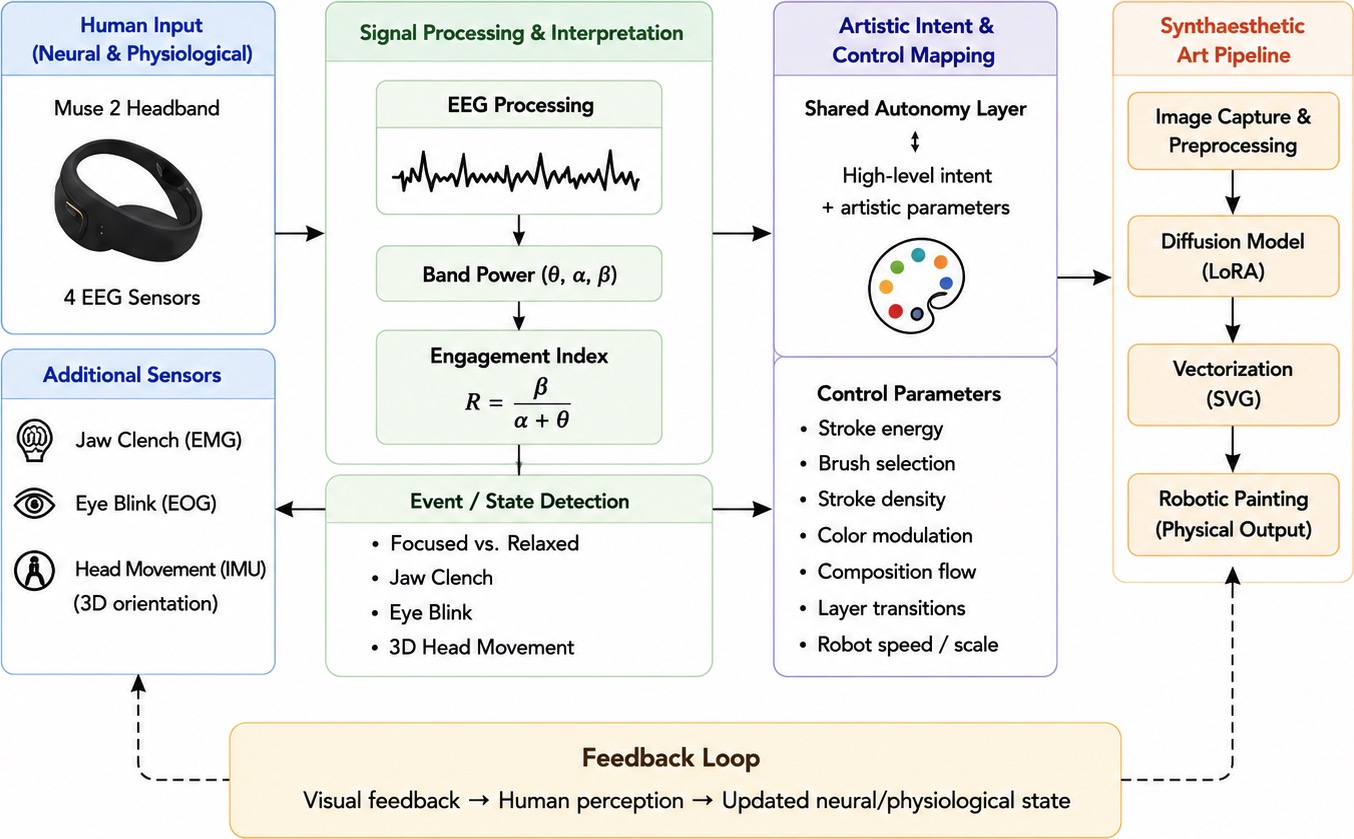}
    \caption{Overall System Architecture: The Synthaesthetic BCI framework integrates lightweight neural sensing, multimodal signals, AI-based content generation, and robotic execution within a shared autonomy loop.}
    \label{fig:placeholder}
\end{figure}

The current prototype utilises the Muse 2 headband, a lightweight consumer neurotechnology device containing four EEG channels alongside inertial measurement sensors and additional physiological signal inputs. While substantially lower in spatial resolution than research-grade EEG systems, the Muse 2 provides several critical advantages for our target population. For individuals living with ALS or related motor degenerative conditions, lengthy setup procedures involving wet electrodes, conductive gels, and high-channel-count headsets create substantial physical and psychological barriers to spontaneous creative interaction. By contrast, the Muse 2 can be worn and activated within minutes, enabling a more natural and emotionally accessible entry point into creative practice.

Relaxed and focused mental states are classified using the beta/(alpha+theta) engagement index, a widely used EEG-derived measure of attentional engagement and cognitive workload [5,6]. Raw EEG signals are acquired at 256 Hz from a Muse 2 headset and processed using Welch's power spectral density estimation method [7] over a rolling 4-second window with 50 percent overlap, a configuration aligned with real-time BCI signal processing practice. The engagement index is computed as the ratio of beta power to the sum of alpha and theta power; elevated beta relative to alpha and theta is associated with attentive or task-engaged cognitive states, while increased alpha/theta activity is associated with relaxed or idle states [8]. A hysteresis state machine with two thresholds, focus entry at ratio greater than 0.20 and relax entry at ratio greater than 0.12, is applied to suppress rapid state flickering at the classification boundary, yielding stable discrete labels of focused, relaxed, or neutral.

\begin{figure}
    \centering
    \includegraphics[width=1\linewidth]{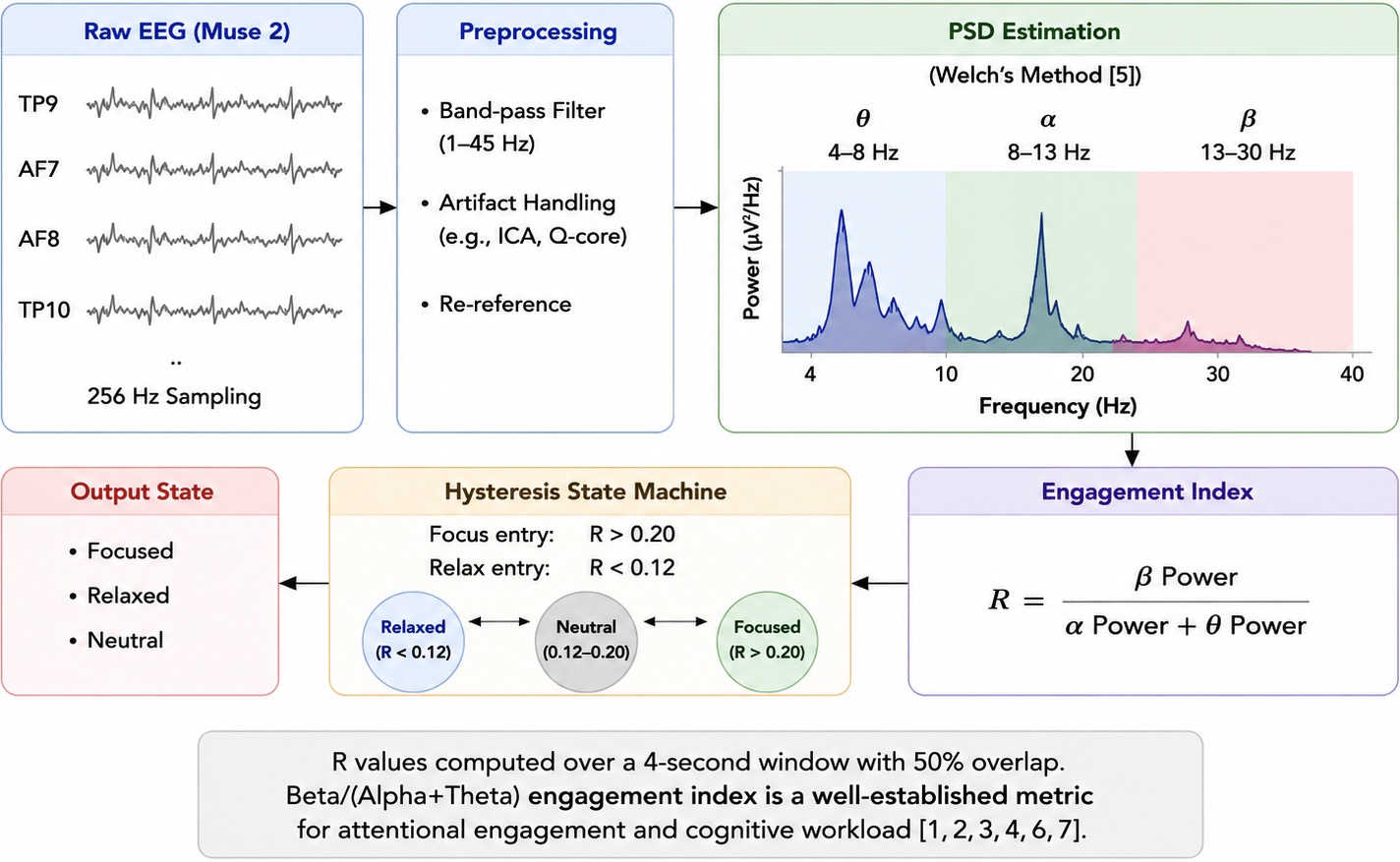}
    \caption{EEG Engagement Processing Pipeline: Computation of the beta/(alpha+theta) engagement index and state classification using a rolling window PSD and hysteresis thresholds}
    \label{fig:placeholder}
\end{figure}

Rather than attempting full high-dimensional neural decoding in the current implementation, the system focuses on robust extraction of a smaller set of stable and usable expressive signals. These include relaxed-to-focused cognitive state transitions, jaw clench detection, eye blink events, and three-dimensional head movement derived from the onboard inertial sensors. While comparatively simple, these signals provide a rich multimodal control vocabulary capable of influencing robotic artistic behaviour in meaningful ways.

Within the Synthaesthetic pipeline, these signals operate as expressive modulation parameters rather than direct low-level robotic commands. For example, sustained attentional focus may influence stroke continuity or drawing persistence, while relaxed states may increase abstraction or motion fluidity. Jaw clench events can trigger state transitions, brush changes, or compositional layering behaviours. Eye blinks may function as discrete interaction cues analogous to performer gestures in earlier Synthaesthetic systems [1-3], while inertial head movement provides continuous spatial modulation capable of influencing composition, stroke direction, or robotic movement dynamics.

Importantly, the system deliberately avoids attempting to map noisy low-resolution EEG signals directly onto high-degree-of-freedom robotic trajectories. Such an approach would recreate the control bottleneck historically associated with non-invasive BCIs and would likely produce frustrating and cognitively exhausting interaction patterns. Instead, the framework adopts a shared autonomy paradigm in which the robotic system absorbs low-level kinematic complexity while the participant maintains continuous high-level expressive influence over the evolving artwork [14-16].

This design philosophy directly extends concepts established in earlier Synthaesthetic systems. Previous implementations translated violin acoustics, facial expressions, and embodied gestures into robotic painting behaviors through multimodal mappings [1-4]. The present framework replaces these external physical performance modalities with lightweight physiological and cognitive signals, preserving the concept of the robot as an expressive prosthesis while significantly expanding accessibility [3].

\begin{figure}
    \centering
    \includegraphics[width=1\linewidth]{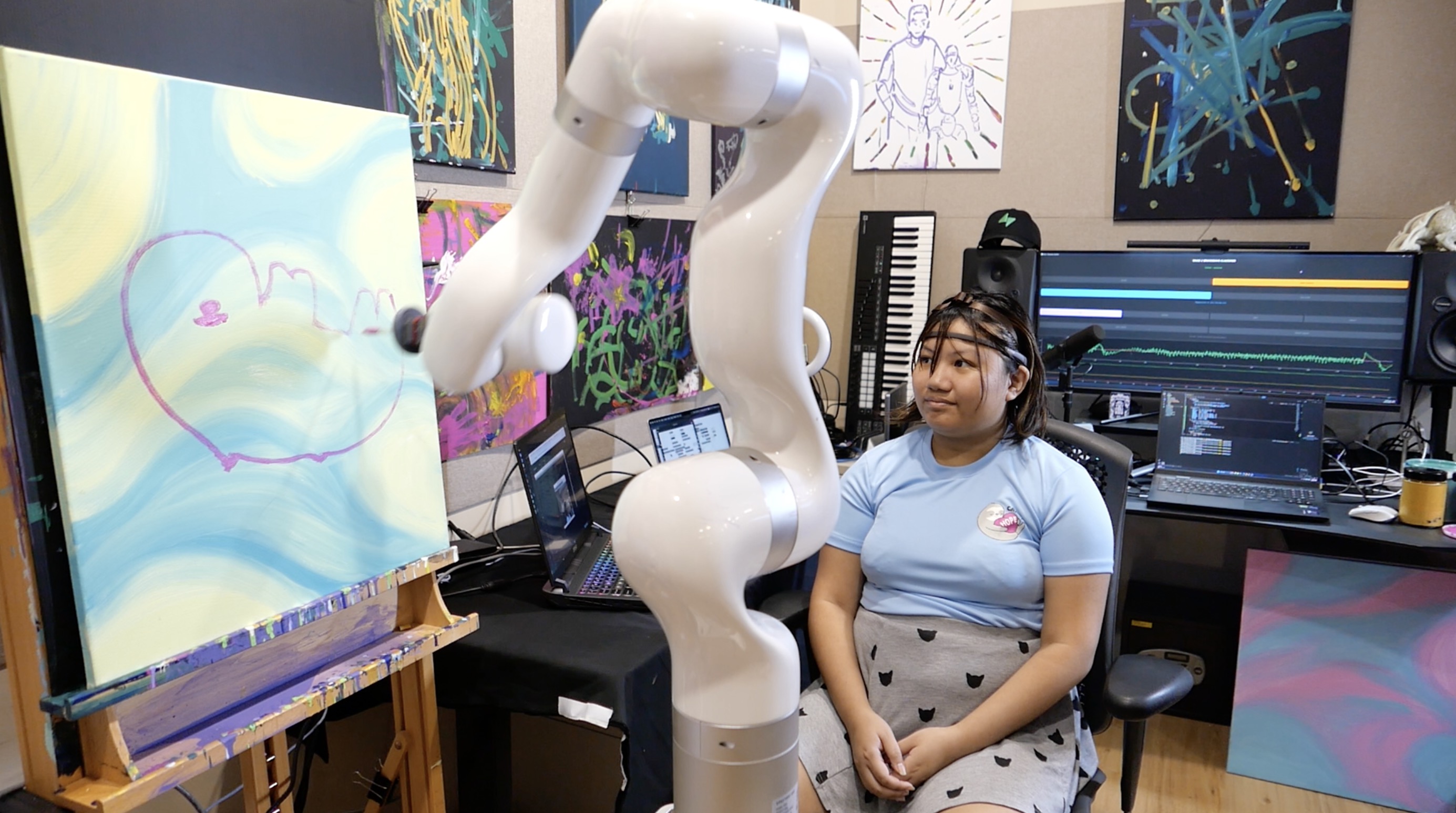}
    \caption{Synthaesthetic BCI system in use by a participant with ALS}
    \label{fig:placeholder}
\end{figure}

The current system therefore represents an intermediate stage between gesture-driven human-robot creative collaboration and future high-bandwidth neural co-creation systems. Emerging EEG foundation models such as LaBraM, CBraMod, REVE, and Brain3D suggest a future pathway toward richer semantic decoding of perceptual intent from non-invasive neural activity [9-12]. However, these models presently depend upon substantially higher channel counts, more controlled acquisition environments, and significantly greater computational complexity than is practical for everyday creative use by individuals with severe physical impairments.

Accordingly, the Synthaesthetic BCI framework adopts a deliberately pragmatic position. Rather than pursuing maximal neural decoding fidelity at the expense of usability, the system prioritises immediacy, comfort, emotional engagement, and sustained creative participation. In this sense, the work should not be viewed as a completed neural intent decoding system, but as an accessible human-centred bridge between embodied creative robotics and future non-invasive neural co-creation architectures.

\section{Conclusion}

The convergence of EEG foundation models, multimodal reasoning architectures, and shared autonomy robotics has created new possibilities for expressive assistive technologies. By integrating these advances with the Synthaesthetic Art framework and its preceding embodied creative robotics systems, the proposed architecture demonstrates how generative AI and robotic systems can restore meaningful creative agency to persons with severe motor impairments [1-4].

Rather than limiting assistive robotics to utilitarian functions, this framework positions human-machine collaboration as a pathway toward identity preservation, decentralised authorship, and high-fidelity artistic expression. The proposed system reframes the robot not as a replacement for human capability, but as an adaptive prosthetic extension of human imagination itself.

Future work should focus on experimental validation of the proposed architecture through real-time EEG integration, adaptive shared autonomy tuning, and longitudinal evaluation with target user populations. Such studies would provide important insight into how creative robotic systems influence emotional well-being, sense of agency, and sustained engagement over time.

\section{References}

\begin{enumerate}

\item[1] Savery, R., Savery, A., and Baird, J. (2022). Robotic Arm Generative Painting Through Real-time Analysis of Music Performance. Proceedings of the 10th International Conference on Human-Agent Interaction (HAI 2022), 253-255.
\item[2] Savery, R., and Baird, J. (2024). Redefining Artistic Boundaries: A Real-Time Interactive Painting Robot for Musicians. NeurIPS 2024 Creative AI Track.
\item[3] Savery, R., Savery, A., and Baird, J. (2025). ViolinBrush: Human-Expressive Mappings for Real-Time Robotic Painting. Proceedings of the 13th International Conference on Human-Agent Interaction (HAI 2025).
\item[4] Baird, J., Chen, I., Song, J., Kang, M., and Savery, R. (2025). Synthaesthetic Art: Human-Machine Creative Collaboration. NeurIPS 2025.
\item[5] Pope, A. T., Bogart, E. H., and Bartolome, D. S. (1995). Biocybernetic system evaluates indices of operator engagement in automated task. Biological Psychology, 40(1-2), 187-195.
\item[6] Freeman, F. G., Mikulka, P. J., Prinzel, L. J., and Scerbo, M. W. (1999). Evaluation of an adaptive automation system using three EEG indices with a visual tracking task. Biological Psychology, 50(1), 61-76.
\item[7] Welch, P. D. (1967). The use of fast Fourier transform for the estimation of power spectra: A method based on time averaging over short, modified periodograms. IEEE Transactions on Audio and Electroacoustics, 15(2), 70-73.
\item[8] Raufi, B., et al. (2022). An Evaluation of the EEG Alpha-to-Theta and Beta-to-Alpha+Theta Ratios as Indicators of Mental Workload. Frontiers in Neuroinformatics.
\item[9] Jiang, W.-B., Zhao, L.-M., and Lu, B.-L. (2024). Large Brain Model for Learning Generic Representations with Tremendous EEG Data in BCI. International Conference on Learning Representations (ICLR 2024).
\item[10] Wang, Z., et al. (2025). CBraMod: A Criss-Cross Brain Foundation Model for EEG Decoding. International Conference on Learning Representations (ICLR 2025).
\item[11] Benchetrit, Y., et al. (2025). REVE: A Foundation Model for EEG - Adapting to Any Setup with Large-Scale Pretraining on 25,000 Subjects. NeurIPS 2025.
\item[12] Brain3D: EEG-to-3D Decoding of Visual Representations via Multimodal Reasoning. (2026). arXiv preprint.
\item[13] 1BT: One-Block Transformer for EEG-Based Cognitive Workload Assessment. (2026). arXiv preprint.
\item[14] Levels of shared autonomy in brain-robot interfaces: enabling multi-robot multi-human collaboration for activities of daily living. (2025). Frontiers in Human Neuroscience.
\item[15] CoNav Chair: Development and Evaluation of a Shared Control-based Wheelchair for the Built Environment. (2025). arXiv preprint.
\item[16] Shared Autonomy Assisted by Impedance-Driven Anisotropic Guidance Field. (2026). arXiv preprint.

\end{enumerate}

\end{document}